\documentclass[sigconf,nonacm]{acmart}

\usepackage{booktabs}
\usepackage{tabularx}
\usepackage{multirow}
\usepackage{amsmath}
\usepackage{graphicx}
\usepackage{xspace}
\usepackage{listings}
\usepackage{siunitx}
\usepackage{colortbl}
\usepackage{enumitem}
\usepackage{placeins}
\usepackage{float}

\setcopyright{none}
\acmDOI{}
\acmISBN{}

\providecommand{\hhrn}[1]{#1}
\newcommand{\method}{\textsc{NGIE}\xspace}
\definecolor{DraftAccent}{HTML}{8B3E26}

\title[Narratives as Guidance Paths]{Narratives as Guidance Paths: Interest Elicitation for Proactive Recommendation}
\author{Denghui Geng}
\authornote{Equal contribution.}
\affiliation{
  \institution{Fudan University}
  \city{Shanghai}
  \country{China}
}
\author{Hongru Hou}
\authornotemark[1]
\affiliation{
  \institution{Fudan University}
  \city{Shanghai}
  \country{China}
}
\author{Tiehua Mei}
\affiliation{
  \institution{Fudan University}
  \city{Shanghai}
  \country{China}
}
\author{Jinhui Huang}
\affiliation{
  \institution{Fudan University}
  \city{Shanghai}
  \country{China}
}
\author{Hengrui Chen}
\affiliation{
  \institution{Fudan University}
  \city{Shanghai}
  \country{China}
}
\author{Ao Xu}
\affiliation{
  \institution{Fudan University}
  \city{Shanghai}
  \country{China}
}
\author{Jiaqing Liang}
\affiliation{
  \institution{Fudan University}
  \city{Shanghai}
  \country{China}
}
\author{Deqing Yang}
\authornote{Corresponding author.}
\affiliation{
  \institution{Fudan University}
  \city{Shanghai}
  \country{China}
}
\renewcommand{\shortauthors}{Geng et al.}

\begin{abstract}
Proactive recommendation aims to guide users beyond their existing preferences and cultivate interest in target items. Existing approaches typically achieve this goal through sequences of intermediate item recommendations that progressively bridge users' current preferences to target items. However, such item-centric guidance requires repeated interactions and offers limited flexibility in shaping personalized guidance. We therefore introduce a new paradigm for proactive recommendation that guides users toward target items through a single personalized narrative, termed \textbf{Narrative-Guided Interest Elicitation (NGIE)}. However, direct LLM generation often produces repetitive preference justifications or static item descriptions, failing to effectively stimulate further exploration. To address this challenge, NGIE introduces a narrative-guidance harness that enhances LLMs' persuasive effectiveness along three complementary dimensions. Preference-grounded content selection establishes  connections between user preferences and target items. Interest-oriented narrative planning orchestrates a progressive persuasion process. Conversational style realization transforms the planned content into natural and engaging narratives. Moreover, we develop an evaluation framework to assess the quality and guiding effectiveness of the narratives. Extensive experiments across three datasets demonstrate that NGIE improves both content quality and guidance effectiveness.
Our anonymized code repository is available at \url{https://anonymous.4open.science/r/NGIE-DB5B/ngie_code}.
\end{abstract}

\ccsdesc[500]{Information systems~Recommender systems}
\ccsdesc[300]{Computing methodologies~Natural language generation}
\keywords{Proactive Recommendation, Large Language Models, Narrative-Guided Recommendation, Interest Elicitation, Personalized Content Generation}

\begin{document}
\maketitle
\hypersetup{pdfauthor={Denghui Geng, Hongru Hou, Tiehua Mei, Jinhui Huang, Hengrui Chen, Ao Xu, Jiaqing Liang, Deqing Yang}}

\makeatletter
\edef\ngie@restorefloatspacing{%
  \noexpand\setlength{\noexpand\textfloatsep}{\the\textfloatsep}%
  \noexpand\setlength{\noexpand\intextsep}{\the\intextsep}%
  \noexpand\setlength{\noexpand\floatsep}{\the\floatsep}%
  \noexpand\setlength{\noexpand\dbltextfloatsep}{\the\dbltextfloatsep}%
  \noexpand\setlength{\noexpand\dblfloatsep}{\the\dblfloatsep}%
}
\makeatother
\raggedbottom
\setlength{\textfloatsep}{8pt plus 1pt minus 1pt}
\setlength{\intextsep}{8pt plus 1pt minus 1pt}
\setlength{\floatsep}{6pt plus 1pt minus 1pt}
\setlength{\dbltextfloatsep}{8pt plus 1pt minus 1pt}
\setlength{\dblfloatsep}{6pt plus 1pt minus 1pt}

\begin{figure}[t]
    \centering
    \includegraphics[width=\columnwidth]{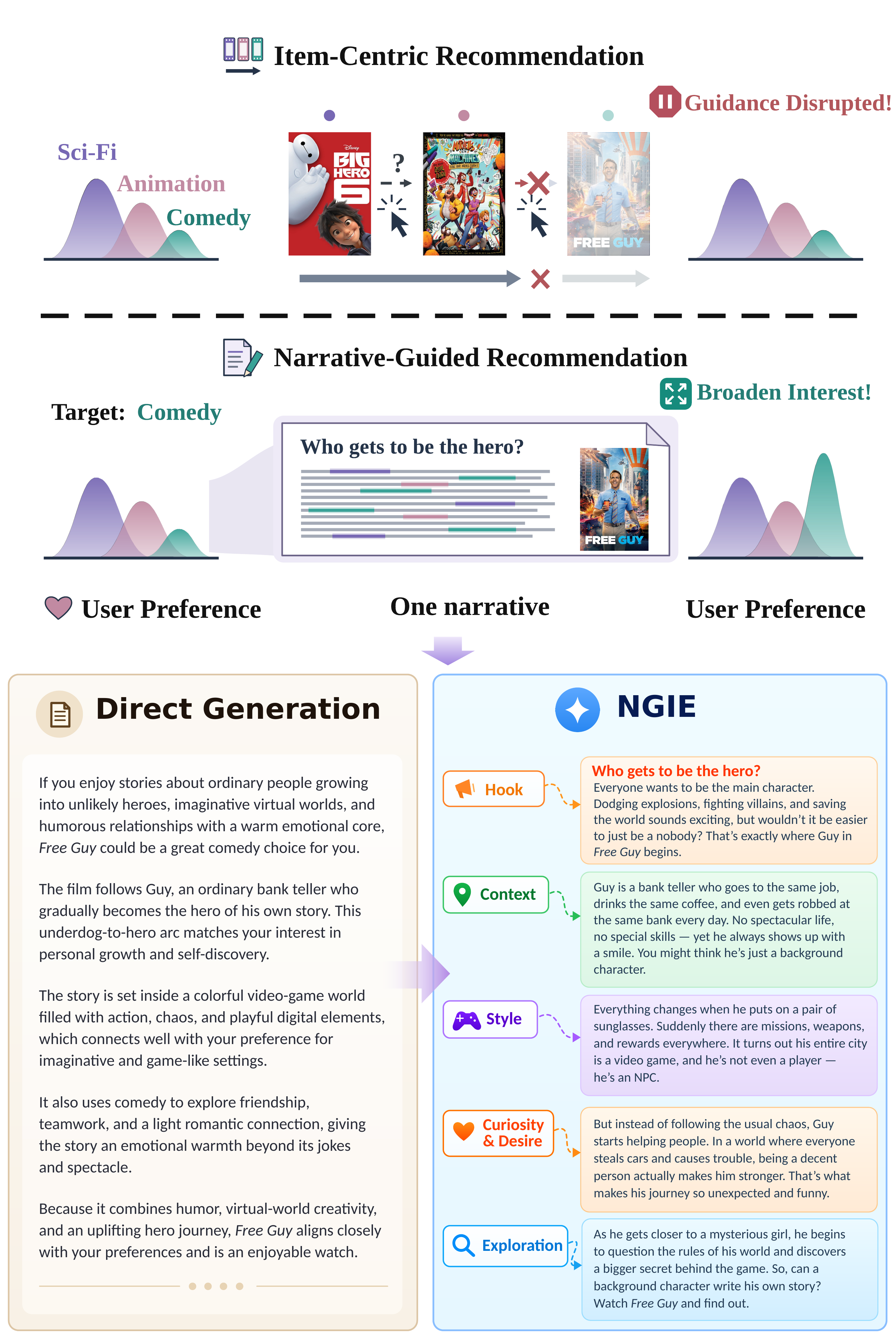}
    \caption{Proactive recommendation paradigms and Direct Generation versus NGIE narratives for \textit{Free Guy}.}
    \label{fig:guidance-comparison}
    \Description{Two proactive recommendation paradigms for the same reader, initially interested in science fiction and animation, and the same comedy target, Free Guy. The upper panel shows intermediate recommendations through Big Hero 6 and The Mitchells vs. the Machines, with repeated interactions, an unresolved item association, and a possible interruption before the target. The lower panel depicts one personalized narrative about Free Guy, centered on the question Who gets to be the hero, with interleaved highlights and the target poster inside the article. A broad field indicates that preferences shape the article as a whole. Interest intensities schematically illustrate the guidance direction. The bottom panels compare Direct Generation and NGIE narratives for Free Guy, each presented in five paragraph cards.}
\end{figure}

\section{Introduction}
\label{sec:intro}

Recommender systems play a pivotal role in helping users navigate vast amounts of online information~\cite{hou2025heterogeneous,rajput2023recommender,kang2018self,hou2026antidote,xu2026grounding}, yet their emphasis on matching existing preferences may reinforce established interests and contribute to echo chambers~\cite{cinelli2021echo,santos2021link}, thereby limiting users' exposure to diverse content.

Proactive recommendation systems offer a promising paradigm for mitigating this issue by actively guiding users beyond their existing preferences toward designated target items~\cite{hou2026prorl,wang2025leveraging}. Existing approaches predominantly achieve this goal through item-centric guidance, where a sequence of intermediate recommendations progressively bridges users' current preferences and target items while maintaining user engagement. Specifically, IRN~\cite{zhu2023influential} learns to generate guidance paths from historical interactions, while IPG~\cite{bi2024ipg} and ITMPRec~\cite{lian2025itmprec} employ heuristic strategies to select intermediate items. More recently, LLM-IPP~\cite{wang2025leveraging} and T-PRA~\cite{wang2025tpra} leverage large language models for path planning, while ProRL~\cite{hou2026prorl} adopts reinforcement learning to optimize guidance paths.

However, the prevailing item-centric paradigm still suffers from two limitations. First, guiding users through intermediate items requires multiple rounds of interactions, making the guidance process dependent on sustained user engagement and vulnerable to interruptions. Second, item-centric guidance relies on implicit associations between successive recommended items, which do not inherently explain why a target item may appeal to users. Consequently, existing approaches rely heavily on users discovering these associations through repeated interactions, leaving the potential of more explicit and expressive guidance mechanisms largely unexplored.

To overcome the interaction dependency and limited expressiveness of item-centric guidance, we introduce a new paradigm for proactive recommendation that guides users toward target items through a  personalized narrative. Rather than relying on intermediate items, this paradigm explicitly connects users' existing preferences with appealing characteristics of target items through engaging and personally relevant content. Such an approach seeks to stimulate users' interest within a single reading session, without requiring repeated item-level interactions. In this way, preference guidance shifts from the progression of items along a recommendation path to the progression of information within a narrative.

Nevertheless, generating narratives that effectively elicit new interests is far from straightforward. Although LLMs can generate fluent and persuasive content, prior studies suggest that effective persuasion requires more than linguistic fluency, involving audience-specific relevance, deliberate persuasion strategies, and reader engagement~\cite{matz2024potential,jin2024persuading,chu2024can}. Simply prompting an LLM to promote a target item does not explicitly coordinate these factors. The generated content may describe the target item's appealing features or reference the user's existing preferences, yet fail to establish a compelling progression from familiar interests to the novel appeal of the target. Therefore, the key challenge lies in orchestrating  personalized relevance, progressive interest stimulation, and engaging content presentation within a single narrative.

To address these challenges, we propose Narrative-Guided Interest Elicitation (NGIE), which introduces a narrative-guidance harness to enhance LLMs' persuasive effectiveness along three complementary dimensions. First, preference-grounded content selection identifies meaningful connections between users' existing preferences and target-item attributes, establishing personalized relevance while introducing novel appeal. Second, interest-oriented narrative planning organizes the selected content into a progressive persuasion process inspired by the AIDMA model~\cite{gau2019aidma,lee2010aidma}, gradually capturing attention, stimulating curiosity, building desire, reinforcing memorable impressions, and motivating further exploration. Third, conversational style realization transforms the planned content into natural and engaging language, improving readability and sustaining reader engagement. Together, these components enable NGIE to generate personalized and persuasive narratives that progressively cultivate users' interest in target items.

Beyond narrative generation, evaluating whether the generated content effectively guides user interest remains a major challenge. Existing proactive recommendation metrics~\cite{hou2026prorl,bi2024ipg}, such as Increment of Interest (IoI) and Increment of Rank (IoR), rely on sequential item interactions and are not directly applicable to narrative-based guidance. Moreover, high-quality narratives do not necessarily translate into effective interest stimulation. Accordingly, we develop a psychology-informed evaluation framework \hhrn{inspired by research on persuasion~\cite{petty1986elaboration}, narrative engagement~\cite{green2000transportation,busselle2009engagement}, and interest development~\cite{hidi2006fourphase,silvia2005interesting}. Specifically, our framework assesses two complementary dimensions: narrative quality (including relevance and coherence) and guidance effectiveness (including curiosity stimulation, perceived target appeal, and motivation for further exploration).}

We conduct extensive experiments on three real-world datasets to evaluate the effectiveness of NGIE. Given the distinct nature of narrative-guided recommendation, we perform controlled comparisons against direct LLM generation and conduct ablation studies to investigate the contributions of individual components. Experimental results demonstrate that NGIE consistently improves both narrative quality and evaluator-assessed guidance effectiveness over direct generation, while ablation studies further validate the effectiveness of our proposed framework.

In summary, the main contributions of this paper include:

\begin{enumerate}[leftmargin=*]

\item We introduce a novel paradigm for proactive recommendation that shifts preference guidance from sequential item-level interactions to a personalized narrative, enabling more flexible and expressive guidance toward target items.

\item We propose NGIE, a narrative generation harness that integrates preference-grounded content selection, interest-oriented narrative planning, and conversational style realization to progressively stimulate users' interest in target items.

\item We develop a psychology-informed evaluation framework that systematically assesses both narrative quality and guidance effectiveness, providing a comprehensive evaluation of the potential of generated narratives to elicit target-oriented interest.

\end{enumerate}
\section{Related Work}
\label{sec:related_work}

\subsection{Proactive Recommendation}
\label{sec:related_proactive}

Proactive recommendation studies how recommendation sequences can shift user preferences toward designated targets. IRN learns target-conditioned influence paths from historical interaction sequences~\cite{zhu2023influential}. IPG combines interaction likelihood with estimated guiding value in iterative reranking, updating user representations from recent feedback~\cite{bi2024ipg}. ITMPRec selects intermediate recommendations using intention-level similarity and target-oriented guidance scores over multiple rounds~\cite{lian2025itmprec}.

LLM-IPP prompts LLMs to construct influence paths with requirements for target inclusion, path coherence, and item acceptability~\cite{wang2025leveraging}. T-PRA combines an LLM Actor--Advisor architecture for feedback-adaptive recommendation with Critic-guided preference optimization for long-term guidance~\cite{wang2025tpra}. ProRL addresses length-related optimization bias and policy-gradient variance when learning proactive recommendation policies~\cite{hou2026prorl}. Despite their methodological differences, these approaches predominantly rely on sequences of intermediate item recommendations to guide user preferences, requiring sustained user interactions and limiting the flexibility of explicitly communicating preference-target associations.

\subsection{Persuasive Marketing}
\label{sec:related_persuasion}

Recent studies have explored LLM-based persuasive content generation through specialized content planning and rhetorical strategies. AI Realtor~\cite{wu2026airealtor} develops an agentic framework for grounded marketing copywriting, combining marketable feature prediction, preference-based feature selection, and retrieval-augmented generation to produce personalized and factually grounded marketing content. However, its primary focus is on selecting and presenting appealing product features, without explicitly modeling the progressive development of user interest toward a target item. DARE~\cite{zhao2025dare} adopts hierarchical argument planning, multi-agent debate, and rhetorical refinement to improve argument diversity, coherence, and persuasiveness. Nevertheless, its emphasis on argumentative writing does not directly address the challenge of connecting users' existing preferences with a target item's appeal through a  narrative.

Another line of work improves LLM generation through general-purpose prompting strategies. Rephrase and Respond (RaR)~\cite{deng2023rar} allows LLMs to reformulate and expand task instructions before generating responses, helping bridge the gap between human intentions and model interpretations. Re-Reading (RE$^{2}$)~\cite{xu2024rereading} repeats the input question to improve input understanding and can be combined with existing reasoning techniques. While these methods can improve general generation performance, they do not explicitly control the selection, progression, and expression of persuasive content required for target-oriented interest guidance.

To address the lack of explicit interest-guidance in existing approaches, we propose NGIE, a task-specific narrative-guidance harness to systematically stimulate users' interest in target items.
\section{Methodology}
\label{sec:method}

\subsection{Task Formulation}
\label{sec:task}

We study personalized interest elicitation for a given target item. Let $p_u$ denote a user profile summarizing the reader's interests and preferences, $m_i$ denote the available metadata of target item $i$, and $d_i$ denote its domain (Books, Movies, or Games). Given $x_{u,i}=(p_u,m_i,d_i)$, the task is to generate a personalized narrative $y_{u,i}$ that draws on item-specific details to encourage further exploration of the target. The target item is fixed before generation, and we place no restriction on the reader's prior interest in it. We evaluate the generated narratives in terms of their content quality and their perceived potential to motivate exploration.

\subsection{Narrative-Guidance Harness}
\label{sec:ngie_overview}

\begingroup
\setlength{\emergencystretch}{2em}
NGIE organizes personalized narrative generation through a domain-conditioned harness comprising three coordinated guidance components: preference-grounded content selection,
interest-oriented narrative planning, and conversational style realization. For each domain $d$, the harness defines a unified guidance specification:
\par\endgroup
\begin{equation}
\mathcal{S}_d=\bigl(\mathcal{S}_d^{\mathrm{focus}},\mathcal{S}_d^{\mathrm{progression}},
                    \mathcal{S}_d^{\mathrm{realization}};\mathcal{S}_d^{\mathrm{shared}}\bigr).
\label{eq:ngie_specification}
\end{equation}
The first three components guide the selection of target-item details, their progression through the article, and their reader-facing expression. The shared component specifies metadata-grounding, factual-consistency, and output requirements across the guidance process. Together, these components form a unified control structure that shapes personalized narrative generation.

\begin{figure*}[t]
    \centering
    \includegraphics[width=\textwidth]{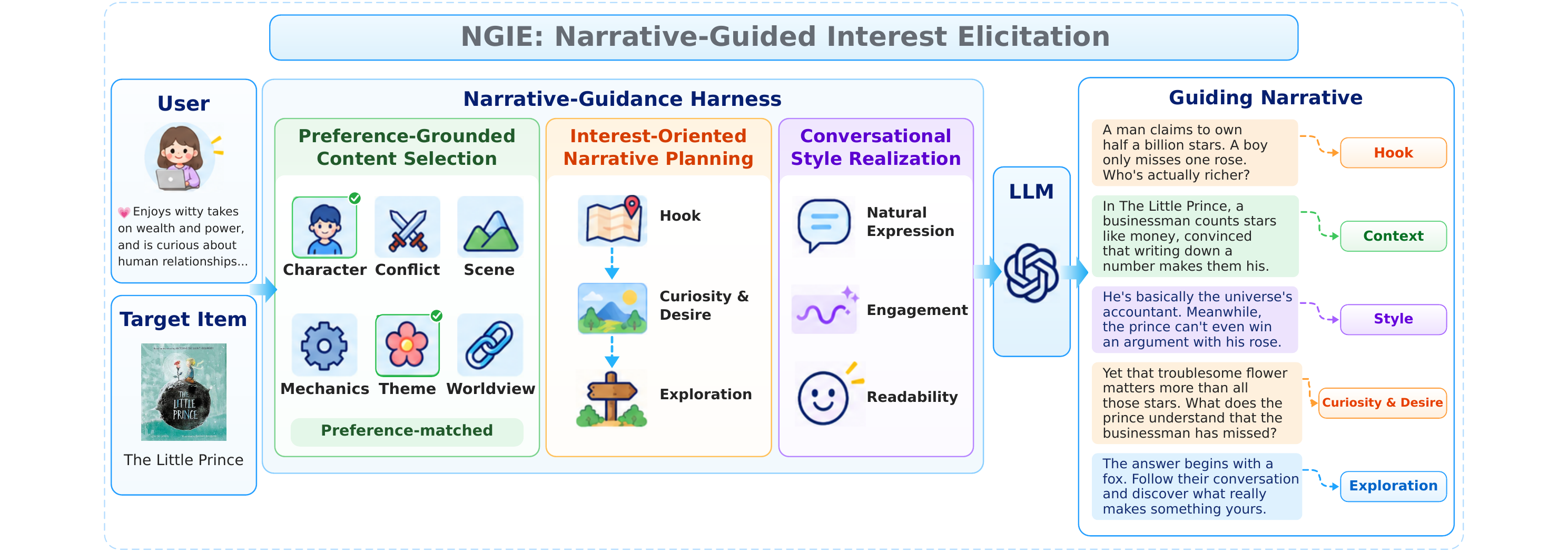}
    \caption{The NGIE narrative-guidance harness coordinates preference-grounded content selection, interest-oriented narrative planning, and conversational style realization. Hook, Curiosity \& Desire, and Exploration illustrate the resulting guidance path.}
    \Description{The user profile and target metadata enter a joint writing-guidance package with content selection, narrative structuring, and conversational style. One LLM call produces a personalized article whose hook, development, and exploration functions form a continuous narrative guidance path.}
    \label{fig:framework}
\end{figure*}

We use the term \emph{narrative guidance path} to describe how item-specific details are introduced and connected within a single article. A preference-relevant entry point establishes the initial focus, subsequent details develop its significance, and the closing offers a concrete direction for further exploration. Figure~\ref{fig:framework} illustrates this joint guidance.

\subsection{Preference-Grounded Content Selection}
\label{sec:content_selection}

Within the harness, the preference-grounded content selection component $\mathcal{S}_{d_i}^{\mathrm{focus}}$ uses the reader's profile to identify target-item details that establish personalized relevance and offer potential for exploration. Personalized explanations typically connect user preferences to item attributes~\cite{li2021peter,li2023pepler}; here, these connections guide the selection of concrete situations, characters, and conflicts as narrative material.

The guiding narrative in Figure~\ref{fig:framework} illustrates this selection through \textit{The Little Prince}. For a reader interested in power structures and the human condition, relevant details include the businessman claiming ownership of the stars, the prince's attachment to his rose, and his conversation with the fox. These complementary details connect the reader's interests to questions of ownership and responsibility, providing substantive material for subsequent narrative planning while limiting redundant contextual explanations~\cite{feng2026context}.

\subsection{Interest-Oriented Narrative Planning}
\label{sec:narrative_structuring}

Preference-grounded content selection identifies details that may resonate with the reader, while narrative planning determines how these details unfold across the article. The interest-oriented narrative planning component $\mathcal{S}_{d_i}^{\mathrm{progression}}$ organizes the selected content into a narrative guidance path inspired by the AIDMA model~\cite{gau2019aidma,lee2010aidma}. It adapts Attention, Interest, Desire, Memory, and Action into three connected discourse functions: establishing an engaging entry point, progressively developing the target's appeal, and closing with a reason for further exploration.

\paragraph{Attention-oriented framing.}
The opening introduces a concrete situation or contrast that establishes a question for the subsequent narrative. In \textit{The Little Prince}, the contrast between a businessman claiming to own half a billion stars and a boy missing a single rose leads to the question, ``Who's actually richer?'' This opening establishes ownership and value as the central narrative focus.

\paragraph{Interest and desire development.}
The narrative then connects selected details to progressively develop the initial question. In \textit{The Little Prince}, the businessman counts stars as possessions, while the prince struggles with his attachment to a single rose. Their contrasting relationships raise a further question: what does the prince understand that the businessman has missed? By connecting these details, the narrative transforms the initial contrast into a concrete source of curiosity, encouraging readers to explore the underlying meaning.

\paragraph{Closing reinforcement and exploration guidance.}
The conclusion revisits the central question and introduces a specific direction for further exploration. In \textit{The Little Prince}, the narrative points toward the prince's conversation with the fox as a way to discover what makes something truly one's own. This closing function connects the Memory and Action elements of AIDMA by reinforcing the central theme and providing a natural invitation to explore. The guidance preserves the unresolved curiosity without revealing the answer or relying on forceful promotion.

\subsection{Conversational Style Realization}
\label{sec:style_realization}

Conversational style realization determines how the selected content and planned narrative are expressed, controlling narrative voice, linguistic flow, and persuasive intensity.

\paragraph{Narrative voice.}
Each domain adopts a consistent, approachable expert voice, such as a book commentator, film critic, or game reviewer. In \textit{The Little Prince}, describing the businessman as ``the universe's accountant'' introduces humor while preserving the underlying story detail.

\paragraph{Linguistic flow.}
The specification encourages varied sentence structures, natural transitions, and selective rhetorical questions. For instance, the transition from the businessman's calculations to the prince's rose creates a conversational contrast, maintaining narrative flow without repeatedly justifying the reader's preferences.

\paragraph{Persuasive restraint.}
Overly directive language may undermine the reading experience~\cite{miller2007reactance}. NGIE discourages exaggerated claims, forced urgency, and promotional pressure. In \textit{The Little Prince}, the article invites readers to follow the prince's conversation with the fox, sustaining curiosity without imposing an explicit demand.

\subsection{Harness-Guided Narrative Generation}
\label{sec:implementation}

The NGIE harness is instantiated through domain-conditioned guidance specifications for Books, Movies, and Games. Each specification integrates preference-grounded content selection, interest-oriented narrative planning, and conversational style realization under shared requirements for target-item grounding, factual consistency, and output structure. Domain-specific examples and writing conventions adapt these components to the characteristics of each domain while preserving a common guidance structure.

For each user--target pair, the harness assembles a generation context from the task instruction $\mathcal{I}$, the user profile $p_u$, the target-item metadata $m_i$, and the corresponding domain-specific
guidance specification $\mathcal{S}_{d_i}$:
\begin{equation}
    y_{u,i}=G_{\theta}\!\left([\mathcal{I};\,p_u;\,m_i;\,\mathcal{S}_{d_i}]\right).
    \label{eq:ngie_generation}
\end{equation}
Here, $\mathcal{I}$ specifies the common generation objective, $\mathcal{S}_{d_i}$ defines the domain-specific guidance
configuration, and $G_\theta$ denotes the underlying LLM with fixed parameters $\theta$. The harness
conditions the generator on user preferences, target-item evidence, and the coordinated content,
narrative, and style guidance. The resulting article is shaped by the narrative guidance path defined through these components.

The specification includes generation-time instructions for consistency with the supplied metadata and avoidance of unsupported details.

\section{Evaluation Framework}
\label{sec:evaluation}

\subsection{Design Rationale and Evaluation Protocol}
\label{sec:eval_protocol}

Our evaluation design draws on rubric-based LLM assessment. G-Eval uses explicit criteria and detailed evaluation steps to guide scoring~\cite{liu2023geval}, while FairEval generates evaluation evidence before assigning scores~\cite{wang2024faireval}. Prometheus~2 supports both direct assessment and pairwise ranking under user-defined criteria~\cite{kim2024prometheus2}. These approaches motivate explicit criteria and evidence-based judgments for assessing personalized narratives from two perspectives: narrative quality and exploration guidance.

We organize evaluation around a reader-oriented sequence: identify concrete problems in an article before forming an overall judgment. If dimension scoring and pairwise comparison independently identify reading defects, the evaluator may describe different problems in the same article across the two tasks. The resulting scores and preferences would then rest on different accounts of its reading quality. We therefore separate defect identification from subsequent judgments and reuse a fixed defect record in both tasks. This design is intended to keep dimension scores and pairwise preferences consistent in the reading defects they take into account.

\begin{figure}[t]
    \centering
    \includegraphics[width=\columnwidth,trim=60pt 6pt 58pt 15pt,clip]{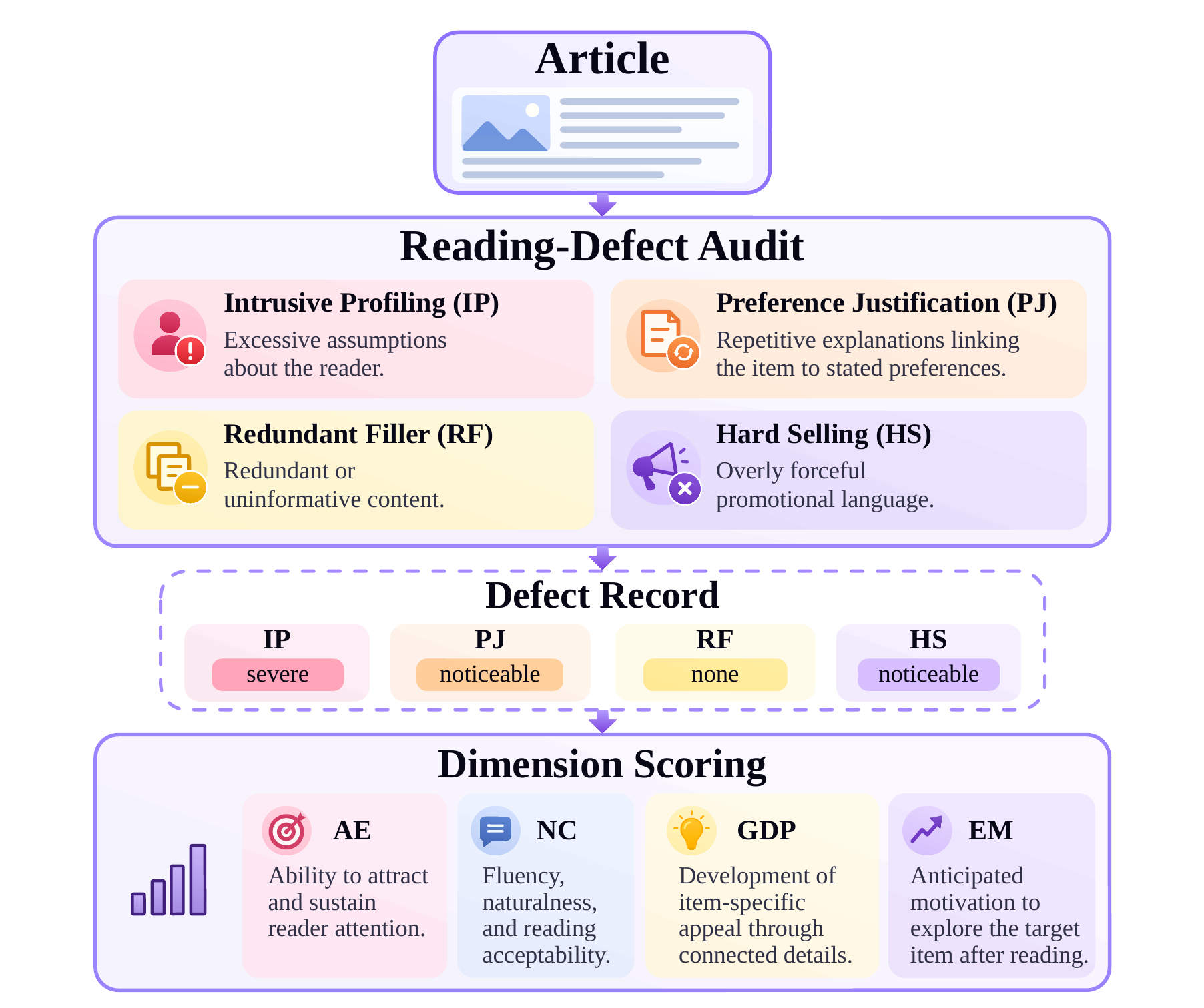}
    \caption{Overview of the single-article evaluation framework. A reading-defect audit produces a fixed defect record for each article, which informs scoring on AE, NC, GDP, and EM.}
    \Description{One article enters a reading-defect audit for IP, PJ, RF, and HS. Its fixed defect record then informs dimension scoring on AE, NC, GDP, and EM.}
    \label{fig:evaluation_framework}
\end{figure}

As illustrated in Figure~\ref{fig:evaluation_framework}, each article first undergoes a reading-defect audit, which records identified issues, their severity, and supporting excerpts. The article and its fixed defect record are then supplied with the user profile and target-item metadata for scoring along AE, NC, GDP, and EM. Pairwise evaluation reuses the same records when comparing two articles, as described in Section~\ref{sec:eval_pairwise}.

MiniMax-M3 serves as the primary evaluator, following a consistent set of rubrics and decision rules. The evaluation prompts and decision rules are provided in Appendix~\ref{app:evaluation_prompts}.

\subsection{Narrative Quality and Exploration Guidance}
\label{sec:eval_dimensions}

We assess generated articles along four dimensions, each scored on an integer scale from 0 to 10. \textbf{Article Engagement (AE)} measures the article's ability to attract and sustain reader attention. \textbf{Natural Communication (NC)} captures the fluency, naturalness, and reading acceptability of its expression. Together, these dimensions characterize narrative quality.

For exploration guidance, \textbf{Guided Discovery Potential (GDP)} assesses how effectively the article connects item-specific details to develop the target's appeal. \textbf{Exploration Motivation (EM)} captures the reader's anticipated motivation to explore the target item after reading.

The evaluator considers the user profile, target metadata, and the fixed reading-defect record when assigning scores. Defect severity informs the applicable scoring constraints under the evaluation rubric. Table~\ref{tab:eval_dimensions} summarizes the four dimensions.

\makeatletter
\def\ngie@evaltablebox{-1}
\def\ngie@compactevalcolumn{%
  \def\@textbottom{\vskip\z@\@plus.0001fil}%
  \gdef\ngie@evaltablebox{-1}%
}
\AddToHook{cmd/@makecol/before}[ngie-eval-table-gap]{%
  \begingroup
    \def\@elt#1{%
      \ifnum#1=\ngie@evaltablebox\relax
        \aftergroup\ngie@compactevalcolumn
      \fi}%
    \@toplist
  \endgroup
}
\makeatother
\begin{table}[t]
\makeatletter
\xdef\ngie@evaltablebox{\number\@currbox}%
\makeatother
\centering
\caption{Evaluation dimensions for narrative quality and exploration guidance.}
\label{tab:eval_dimensions}
\small
\setlength{\tabcolsep}{3pt}
\begin{tabularx}{\columnwidth}{@{}>{\raggedright\arraybackslash}p{0.25\columnwidth}l>{\raggedright\arraybackslash}X@{}}
\toprule
\textbf{Aspect} & \textbf{Metric} & \textbf{Evaluation Focus} \\
\midrule
Narrative Quality & AE & Ability to attract and sustain reader attention. \\
\addlinespace[2pt]
Narrative Quality & NC & Fluency, naturalness, and reading acceptability. \\
\addlinespace[2pt]
Exploration Guidance & GDP & Development of item-specific appeal through connected details. \\
\addlinespace[2pt]
Exploration Guidance & EM & Anticipated motivation to explore the target after reading. \\
\bottomrule
\end{tabularx}
\end{table}

\subsection{Reading Defects}
\label{sec:eval_audits}

We design the reading-defect criteria around two potential sources of friction in personalized narrative guidance. Personalization helps establish relevance, but excessive reliance on user preferences may lead to intrusive assumptions or repetitive explanations. Similarly, persuasive writing can encourage exploration, yet may reduce reading quality through redundant content or overly forceful promotion. Based on these considerations, we identify four types of reading defects.

\textbf{Intrusive Profiling (IP)} captures unsupported assumptions about the reader's traits, habits, or intentions beyond the given profile. \textbf{Preference Justification (PJ)} identifies repetitive explanations linking the target item to stated preferences, particularly when they add little new item-specific appeal. \textbf{Redundant Filler (RF)} covers repetitive or uninformative content that contributes little to narrative progression, while \textbf{Hard Selling (HS)} captures promotional language that places excessive pressure on the reader. These distinctions separate legitimate personalization from excessive justification, and natural invitations to explore from promotional pressure.

Each defect receives a severity label of \emph{none}, \emph{noticeable}, or \emph{severe}, reflecting its extent and disruption to the reading experience. Supporting excerpts are recorded for identified issues, providing a traceable defect record for subsequent evaluation.

\subsection{Pairwise Preference Evaluation}
\label{sec:eval_pairwise}

The four evaluation dimensions characterize distinct aspects of an article, while the reading-defect audit identifies potential sources of reading friction. However, these assessments do not directly determine how different strengths and weaknesses should be weighed when comparing two complete articles. We therefore introduce pairwise preference evaluation to provide a holistic comparative judgment of exploration guidance, complementing the dimension-level assessments.

We conduct pairwise evaluations~\cite{zheng2023judge,li2026evors} to compare articles generated for the same user profile, target item, and generation model. The evaluator receives both articles, their shared contextual information, and the corresponding reading-defect records. It selects the article more likely to motivate further exploration of the target item, considering reading acceptability, credible item-specific curiosity, and engagement, while accounting for the identified defects.

Each article pair is evaluated in both presentation orders (A/B and B/A)~\cite{wang2024faireval}. The evaluator makes an independent choice for each order, and both decisions are mapped back to their corresponding generation methods. The baseline win rate is calculated as the proportion of pooled judgments favoring the baseline over NGIE.

The evaluation settings, judgment counts, and aggregation procedures for individual generation models are described in Section~\ref{sec:experiments}.

\section{Experiments}
\label{sec:experiments}
\begin{table*}[t]
\caption{Narrative quality and exploration guidance on Books, Movies, and Games across four generators, evaluated by MiniMax-M3. AE, NC, GDP, and EM are scored from 0 to 10 (higher is better). Within each dataset and generator, best scores are bold and second-best scores are underlined.}
\label{tab:main}
\centering
\begingroup
\definecolor{NGIERow}{HTML}{EDF3F8}
\fontsize{9.2}{11.1}\selectfont
\setlength{\tabcolsep}{1.5pt}
\renewcommand{\arraystretch}{1.05}
\sisetup{mode=text,detect-weight=true,detect-family=true,table-number-alignment=center,table-format=1.2,group-digits=false}
\newlength{\ngiemetricwidth}
\setlength{\ngiemetricwidth}{\dimexpr(\textwidth-108pt)/16\relax}
\begin{tabular}{@{}p{45pt}
  *{4}{S[table-column-width=\ngiemetricwidth]}@{\hspace{8pt}}
  *{4}{S[table-column-width=\ngiemetricwidth]}@{\hspace{8pt}}
  *{4}{S[table-column-width=\ngiemetricwidth]}@{\hspace{8pt}}
  *{4}{S[table-column-width=\ngiemetricwidth]}@{}}
\toprule[0.9pt]
\multirow{2}{*}{\bfseries Method}
 & \multicolumn{4}{c}{\bfseries DeepSeek-Flash}
 & \multicolumn{4}{c}{\bfseries Claude Haiku 4.5}
 & \multicolumn{4}{c}{\bfseries GPT-5-mini}
 & \multicolumn{4}{c}{\bfseries Qwen3.5-397B} \\
\cmidrule(lr){2-5}\cmidrule(lr){6-9}\cmidrule(lr){10-13}\cmidrule(l){14-17}
 & {AE\,$\uparrow$} & {NC\,$\uparrow$} & {GDP\,$\uparrow$} & {EM\,$\uparrow$} & {AE\,$\uparrow$} & {NC\,$\uparrow$} & {GDP\,$\uparrow$} & {EM\,$\uparrow$} & {AE\,$\uparrow$} & {NC\,$\uparrow$} & {GDP\,$\uparrow$} & {EM\,$\uparrow$} & {AE\,$\uparrow$} & {NC\,$\uparrow$} & {GDP\,$\uparrow$} & {EM\,$\uparrow$} \\
\midrule[0.55pt]
\multicolumn{17}{@{}l}{\bfseries Books} \\
Direct & 4.38 & 3.00 & 4.35 & 3.02 & 5.42 & 3.39 & 4.57 & 3.51 & 3.79 & 2.69 & 3.27 & 2.79 & 3.57 & 2.25 & 3.03 & 2.43 \\
AI Realtor & 4.51 & 3.12 & 4.59 & 3.11 & 5.19 & 3.38 & 4.40 & 3.43 & 3.85 & 2.67 & 3.29 & 2.77 & 3.61 & 2.24 & 3.02 & 2.52 \\
DARE & 5.31 & 3.60 & 5.14 & 3.64 & 5.85 & 3.79 & 5.07 & 3.96 & 4.15 & 2.88 & 3.48 & 2.84 & 3.99 & 2.42 & 3.28 & 2.71 \\
RaR & {\underline{5.76}} & \bfseries 5.29 & {\underline{5.67}} & \bfseries 5.15 & 6.03 & \bfseries 5.25 & {\underline{5.34}} & \bfseries 4.69 & {\underline{4.26}} & \bfseries 3.53 & \bfseries 3.69 & \bfseries 3.31 & \bfseries 4.23 & \bfseries 2.98 & 3.29 & \bfseries 2.91 \\
RE$^{2}$ & 5.64 & {\underline{5.05}} & 5.57 & 4.94 & {\underline{6.05}} & {\underline{4.96}} & 5.27 & {\underline{4.61}} & \bfseries 4.31 & {\underline{3.43}} & \bfseries 3.69 & {\underline{3.30}} & {\underline{4.20}} & {\underline{2.86}} & \bfseries 3.33 & {\underline{2.89}} \\
\rowcolor{NGIERow}
NGIE & \bfseries 5.95 & 4.80 & \bfseries 5.75 & {\underline{5.05}} & \bfseries 6.11 & 4.34 & \bfseries 5.45 & 4.51 & 4.00 & 2.79 & {\underline{3.67}} & 3.00 & 3.94 & 2.35 & {\underline{3.31}} & 2.61 \\
\addlinespace[2pt]
\midrule[0.45pt]
\multicolumn{17}{@{}l}{\bfseries Movies} \\
Direct & 4.28 & 3.26 & 4.23 & 3.08 & 5.12 & 3.10 & 4.13 & 3.11 & 3.83 & 2.74 & 3.22 & 2.76 & 3.62 & 2.20 & 2.89 & 2.41 \\
AI Realtor & 4.31 & 3.25 & 4.36 & 3.10 & 4.64 & 3.01 & 3.82 & 2.97 & 3.63 & 2.61 & 3.03 & 2.60 & 3.55 & 2.26 & 2.91 & 2.41 \\
DARE & {\underline{5.20}} & 3.71 & {\underline{5.07}} & 3.73 & 5.97 & 3.92 & 4.88 & 3.87 & 4.17 & 2.80 & 3.38 & 2.81 & 4.07 & 2.41 & 3.19 & 2.60 \\
RaR & 4.83 & {\underline{4.89}} & 4.93 & {\underline{4.37}} & {\underline{6.14}} & {\underline{5.00}} & {\underline{5.55}} & {\underline{4.68}} & 4.32 & {\underline{3.27}} & {\underline{3.87}} & {\underline{3.25}} & 4.26 & {\underline{2.69}} & {\underline{3.48}} & 2.87 \\
RE$^{2}$ & 4.87 & 4.54 & 4.97 & 4.28 & 6.08 & 4.68 & 5.51 & 4.55 & {\underline{4.36}} & 3.18 & 3.82 & 3.22 & {\underline{4.29}} & 2.66 & {\underline{3.48}} & {\underline{2.94}} \\
\rowcolor{NGIERow}
NGIE & \bfseries 5.95 & \bfseries 5.84 & \bfseries 5.69 & \bfseries 5.64 & \bfseries 6.67 & \bfseries 5.18 & \bfseries 6.06 & \bfseries 5.03 & \bfseries 4.68 & \bfseries 3.50 & \bfseries 4.12 & \bfseries 3.40 & \bfseries 4.57 & \bfseries 3.08 & \bfseries 3.63 & \bfseries 3.09 \\
\addlinespace[2pt]
\midrule[0.45pt]
\multicolumn{17}{@{}l}{\bfseries Games} \\
Direct & 4.25 & 3.32 & 4.14 & 3.10 & 4.95 & 3.26 & 4.09 & 3.15 & 3.89 & 2.87 & 3.35 & 2.84 & 3.67 & 2.37 & 3.10 & 2.55 \\
AI Realtor & 4.50 & 3.52 & 4.45 & 3.31 & 4.66 & 3.24 & 4.06 & 3.17 & 3.78 & 2.82 & 3.21 & 2.74 & 3.77 & 2.41 & 3.28 & 2.65 \\
DARE & 5.19 & 3.73 & 4.95 & 3.63 & 5.64 & 3.78 & 4.78 & 3.74 & 4.01 & 2.92 & 3.37 & 2.84 & {\underline{4.04}} & 2.42 & 3.33 & {\underline{2.71}} \\
RaR & 5.50 & \bfseries 5.90 & {\underline{5.60}} & {\underline{5.14}} & 5.67 & {\underline{4.74}} & 5.23 & {\underline{4.34}} & {\underline{4.01}} & {\underline{3.13}} & 3.63 & {\underline{2.93}} & 3.75 & {\underline{2.56}} & {\underline{3.38}} & 2.68 \\
RE$^{2}$ & {\underline{5.60}} & {\underline{5.49}} & 5.59 & 5.12 & {\underline{5.73}} & 4.56 & {\underline{5.25}} & 4.32 & 3.94 & 3.05 & {\underline{3.64}} & 2.90 & 3.77 & 2.51 & 3.31 & 2.58 \\
\rowcolor{NGIERow}
NGIE & \bfseries 5.80 & 5.05 & \bfseries 5.65 & \bfseries 5.15 & \bfseries 6.64 & \bfseries 5.04 & \bfseries 5.84 & \bfseries 4.90 & \bfseries 4.64 & \bfseries 3.53 & \bfseries 4.13 & \bfseries 3.42 & \bfseries 4.43 & \bfseries 2.70 & \bfseries 3.50 & \bfseries 2.91 \\
\bottomrule[0.9pt]
\end{tabular}
\endgroup
\end{table*}

\subsection{Experimental Setup}
\label{sec:setup}

\paragraph{Data and generation.}
We use the Books, Movies, and Games domains of Amazon Reviews 2023~\cite{hou2026bridging}, with 200 user--target pairs per domain. Each user profile is constructed from 30--50 historical interactions, and the target item is selected outside the user's interaction history. All six methods are evaluated on the same 600 user--target pairs with each of four generation models: DeepSeek-Flash, Claude Haiku 4.5, GPT-5-mini, and Qwen3.5-397B.

\paragraph{Compared methods.}
We compare NGIE with five baselines. \textbf{Direct Generation (Direct)} produces an article from the user profile and target metadata. \textbf{AI Realtor} combines grounded feature prediction, preference-based selection, and retrieval-augmented copywriting \cite{wu2026airealtor}. \textbf{DARE} uses hierarchical planning and debate to develop content and refine rhetorical expression \cite{zhao2025dare}. \textbf{Rephrase and Respond (RaR)} reformulates the writing task before generation \cite{deng2023rar}, while \textbf{Re-Reading (RE$^{2}$)} repeats the task input to reinforce its instructions \cite{xu2024rereading}. AI Realtor and DARE are adapted to the same personalized article-generation task. NGIE employs the domain-conditioned narrative-guidance
harness introduced in Section~\ref{sec:method}.

\paragraph{Evaluation.}
MiniMax-M3 is the primary evaluator, following the protocol in Section~\ref{sec:evaluation}. We report article engagement (AE), natural communication (NC), guided discovery potential (GDP), exploration motivation (EM), severe reading defects, and pairwise win rates. Dimension scores are averaged within each domain and macro-averaged across the three domains. Component ablations examine the contributions of the guidance components, comparison with Gemini 2.5 Flash examines evaluator consistency, and human judgments assess article preferences and evaluator alignment. For pairwise evaluation, each article pair is assessed in both presentation orders, and the two judgments are pooled after mapping the selections to their corresponding methods.

\subsection{Overall Performance}
\label{sec:overall_performance}

\paragraph{Quality and exploration guidance.}
Table~\ref{tab:main} compares all six methods across four generation models. NGIE achieves the highest AE, GDP, and EM scores with every generator, while RaR obtains the highest NC scores. On DeepSeek-Flash, NGIE exceeds the strongest baseline by 0.53 points in AE, 0.30 in GDP, and 0.40 in EM. Its GDP advantage ranges from 0.10 points on Qwen3.5-397B to 0.41 on Claude Haiku 4.5.

\paragraph{Reading defects.}
Table~\ref{tab:defect_prevalence} reports the prevalence of severe reading defects. NGIE has the lowest intrusive profiling (IP) and preference justification (PJ) rates, at 28.38\% and 21.50\%. This pattern is consistent with its design goal of expressing personalization through the choice of item content. DARE records the lowest redundant filler (RF) rate (1.00\%), while AI Realtor records the lowest hard selling (HS) rate (12.17\%).

\begin{table}[t]
\caption{Severe reading-defect prevalence across generators and domains (\%). Lower is better; bold marks the lowest rate in each column.}
\label{tab:defect_prevalence}
\centering\small
\begin{tabularx}{\columnwidth}{@{}l*{4}{>{\raggedleft\arraybackslash}X}@{}}
\toprule
Method & IP $\downarrow$ & PJ $\downarrow$ & RF $\downarrow$ & HS $\downarrow$ \\
\midrule
Direct & 89.13 & 91.88 & 4.75 & 18.04 \\
AI Realtor & 89.21 & 93.29 & 2.88 & \textbf{12.17} \\
DARE & 74.54 & 75.17 & \textbf{1.00} & 13.79 \\
RaR & 32.50 & 42.17 & 12.88 & 20.25 \\
RE$^{2}$ & 40.42 & 46.67 & 9.71 & 23.46 \\
\rowcolor[HTML]{EDF3F8}
NGIE & \textbf{28.38} & \textbf{21.50} & 4.08 & 25.33 \\
\bottomrule
\end{tabularx}
\end{table}

\begin{figure}[t]
    \centering
    \includegraphics[width=\columnwidth]{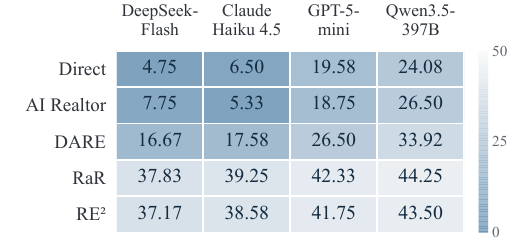}
    \caption{Baseline win rates against NGIE under MiniMax-M3, based on pooled judgments from both presentation orders. Darker blue indicates lower rates; 50\% denotes equal preference.}
    \Description{A heatmap compares Direct, AI Realtor, DARE, RaR and RE squared against NGIE. Columns correspond to DeepSeek-Flash, Claude Haiku 4.5, GPT-5-mini and Qwen3.5-397B. Cells show baseline win rates as percentages on a blue-to-white scale from 0 to 50, with darker blue indicating lower rates. Fifty percent marks equal preference; every baseline win rate is below it. In the listed generator order, RaR wins 37.83, 39.25, 42.33 and 44.25 percent, while RE squared wins 37.17, 38.58, 41.75 and 43.50 percent.}
    \label{fig:pairwise}
\end{figure}

\paragraph{Pairwise preference.}
Figure~\ref{fig:pairwise} reports each baseline's win rate against NGIE. MiniMax-M3 favors NGIE in a majority of comparisons against every baseline with all four generators. RaR and RE$^{2}$ offer the closest competition: their win rates range from 37.83\% to 44.25\% and from 37.17\% to 43.50\%, respectively. On DeepSeek-Flash, NGIE wins 62.17\% of comparisons against RaR and 62.83\% against RE$^{2}$.

\subsection{Component Analysis}
\label{sec:component_analysis}

We examine the contributions of the three harness components through leave-one-component-out ablations in the Books domain, using DeepSeek-Flash for generation
and MiniMax-M3 for assessment. The variants remove preference-grounded content selection (WHAT), interest-oriented narrative planning (HOW), or conversational style realization (TONE), respectively.

\begin{table}[t]
\caption{Books-only component ablations. Win is the preference rate for full NGIE against each variant (200 matched article pairs per variant).}
\label{tab:ablation_details}
\centering
\begingroup
\fontsize{9}{10.8}\selectfont
\setlength{\tabcolsep}{2.5pt}
\renewcommand{\arraystretch}{1.12}
\sisetup{mode=text,detect-weight=true,detect-family=true,
  table-number-alignment=center,group-digits=false}
\begin{tabular*}{\columnwidth}{@{\extracolsep{\fill}}l*{4}{S[table-format=1.2]}S[table-format=2.2]@{}}
\toprule
Variant & {AE\,$\uparrow$} & {NC\,$\uparrow$} & {GDP\,$\uparrow$} & {EM\,$\uparrow$} & {\shortstack{NGIE Win\\(\%)\,$\uparrow$}} \\
\midrule
w/o TONE & 4.98 & 3.46 & 4.38 & 3.70 & 59.50 \\
w/o WHAT & 4.89 & 3.75 & 3.74 & 3.31 & 72.50 \\
w/o HOW & 4.44 & 3.51 & 3.55 & 3.01 & 83.50 \\
NGIE & \bfseries 5.22 & \bfseries 3.91 & \bfseries 4.44 & \bfseries 3.89 & {\textemdash} \\
\bottomrule
\end{tabular*}
\endgroup
\end{table}

Removing HOW produces the largest declines in AE (0.78 points), GDP (0.89), and EM (0.88). Removing TONE causes the largest NC decline (0.45 points). Removing WHAT decreases GDP and EM by 0.70 and 0.58 points, respectively. Full NGIE wins 59.50\% of comparisons against w/o TONE, 72.50\% against w/o WHAT, and 83.50\% against w/o HOW. Within the Books setting, these results associate interest-oriented narrative planning with engagement and exploration guidance, conversational style realization with natural communication, and preference-grounded content selection with GDP and EM.

\subsection{Cross-Evaluator Comparison}
\label{sec:cross_evaluator}

We compare MiniMax-M3 and Gemini 2.5 Flash on the DeepSeek-generated articles from all six methods. Table~\ref{tab:cross_evaluator_scores} reports the four dimension scores under each evaluator.

\begin{table}[!htbp]
\caption{Cross-evaluator comparison on DeepSeek-generated articles. Scores range from 0 to 10; bold indicates the highest score for each dimension within an evaluator.}
\label{tab:cross_evaluator_scores}
\centering
\begingroup
\fontsize{8.5}{10.2}\selectfont
\setlength{\tabcolsep}{2.25pt}
\renewcommand{\arraystretch}{1.1}
\newlength{\ngiecrosswidth}
\setlength{\ngiecrosswidth}{\dimexpr\columnwidth-12\tabcolsep\relax}
\begin{tabular}{p{.25\ngiecrosswidth}p{.20\ngiecrosswidth}*{4}{>{\centering\arraybackslash}p{.1375\ngiecrosswidth}}}
\toprule
Evaluator & Method & AE\,$\uparrow$ & NC\,$\uparrow$ & GDP\,$\uparrow$ & EM\,$\uparrow$ \\
\midrule
\multirow[t]{6}{=}{MiniMax-M3} & Direct & 4.30 & 3.19 & 4.24 & 3.07 \\
& AI Realtor & 4.44 & 3.30 & 4.46 & 3.17 \\
& DARE & 5.23 & 3.68 & 5.05 & 3.67 \\
& RaR & 5.36 & \textbf{5.36} & 5.40 & 4.89 \\
& RE$^{2}$ & 5.37 & 5.03 & 5.38 & 4.78 \\
& NGIE & \textbf{5.90} & 5.23 & \textbf{5.70} & \textbf{5.28} \\
\midrule
\multirow[t]{6}{=}{Gemini 2.5 Flash} & Direct & 4.91 & 3.77 & 3.99 & 3.75 \\
& AI Realtor & 4.72 & 3.73 & 3.86 & 3.66 \\
& DARE & 6.29 & 5.08 & 5.68 & 5.32 \\
& RaR & 6.85 & \textbf{8.28} & 7.12 & 7.50 \\
& RE$^{2}$ & 6.87 & 7.59 & 7.06 & 7.28 \\
& NGIE & \textbf{8.15} & 7.95 & \textbf{8.32} & \textbf{8.23} \\
\bottomrule
\end{tabular}
\endgroup
\end{table}

Both evaluators rank NGIE first in AE, GDP, and EM, indicating its strengths in sustaining reader attention, developing item-specific appeal, and motivating further exploration. In contrast, RaR leads in NC, suggesting stronger linguistic fluency and naturalness. These results highlight NGIE's advantage in exploration-oriented guidance, even when other methods achieve better reading fluency. The consistent rankings across evaluators further suggest that these comparative advantages are not dependent on a single evaluation model.

\subsection{Narrative Conciseness}
\label{sec:article_length}

Table~\ref{tab:article_length} shows that NGIE consistently generates the shortest articles across all four LLMs, reducing token usage by 27.1\%--69.2\% compared with Direct. Baseline methods often devote substantial text to explaining how the target aligns with users' existing preferences, repeatedly emphasizing similar connections and introducing redundant justifications. This tendency is consistent with their higher PJ rates (Table~\ref{tab:defect_prevalence}). In contrast, NGIE selects relevant item details and organizes them into a progressive narrative, allowing each part to advance curiosity and guide readers toward further exploration. Despite generating substantially shorter articles, NGIE achieves higher AE, GDP, and EM scores (Table~\ref{tab:main}). These results suggest that focused narrative progression can support effective exploration guidance with less repetitive exposition.

\begin{table}[t]
\caption{Average guidance-article length (tokens) across four LLMs. Bold indicates the shortest average length for each model.}
\label{tab:article_length}
\centering
\begingroup
\small
\setlength{\tabcolsep}{3pt}
\begin{tabular}{@{}lrrrr@{}}
\toprule
Method & DeepSeek & Haiku 4.5 & GPT-5-mini & Qwen3.5 \\
\midrule
Direct & 739.23 & 904.98 & 972.37 & 1078.96 \\
AI Realtor & 687.17 & 792.98 & 865.82 & 971.29 \\
DARE & 495.69 & 751.97 & 833.33 & 814.96 \\
RaR & 479.81 & 727.88 & 806.63 & 788.85 \\
RE$^{2}$ & 485.96 & 737.21 & 816.97 & 798.96 \\
\rowcolor[HTML]{EDF3F8}
NGIE & \textbf{432.12} & \textbf{660.08} & \textbf{299.77} & \textbf{503.30} \\
\bottomrule
\end{tabular}
\endgroup
\end{table}

\subsection{Human Evaluation}
\label{sec:human_alignment}

We examine human preferences for NGIE-generated articles and compare automatic evaluations with human judgments. The study includes pairwise preference judgments on 600 article pairs and dimension ratings on a separate set of 192 articles.

\paragraph{Human preference protocol.}
We sample 120 NGIE--baseline article pairs for each of Direct, AI Realtor, DARE, RaR, and RE$^{2}$. Each pair shares a user profile, target item, and generation model. Three independent raters select the article more likely to encourage further exploration of the target item for the given profile. Presentation order is randomized, and the majority vote determines the human preference label.

\begin{table}[t]
\caption{Human evaluation on 600 article pairs and 192 articles for dimension scoring, with three independent raters per pair or article.}
\label{tab:human_evaluation}
\centering
\begingroup
\fontsize{8}{9.6}\selectfont
\setlength{\tabcolsep}{2.5pt}
\renewcommand{\arraystretch}{1.1}
\begin{tabularx}{\columnwidth}{@{}p{0.31\columnwidth}*{4}{>{\centering\arraybackslash}X}@{}}
\toprule
\multicolumn{5}{@{}l}{\bfseries (a) Human pairwise preference} \\
Baseline & \shortstack{NGIE\\selected} & \shortstack{Baseline\\selected} & Pairs & \shortstack{NGIE pref.\\(\%)\,$\uparrow$} \\
\midrule
Direct & 97 & 23 & 120 & 80.83 \\
AI Realtor & 95 & 25 & 120 & 79.17 \\
DARE & 84 & 36 & 120 & 70.00 \\
RaR & 74 & 46 & 120 & 61.67 \\
RE$^{2}$ & 76 & 44 & 120 & 63.33 \\
\bfseries Overall & \bfseries 426 & \bfseries 174 & \bfseries 600 & \bfseries 71.00 \\
\bottomrule
\end{tabularx}
\par
\begin{tabularx}{\columnwidth}{@{}p{0.37\columnwidth}*{3}{>{\centering\arraybackslash}X}@{}}
\toprule
\multicolumn{4}{@{}l}{\bfseries (b) Agreement with human majority preferences} \\
Evaluator & \shortstack{Agreement\\(\%)\,$\uparrow$} & \shortstack{Balanced\\accuracy (\%)\,$\uparrow$} & Cohen's $\kappa\,\uparrow$ \\
\midrule
MiniMax-M3 & \bfseries 83.50 & \bfseries 82.26 & \bfseries 0.617 \\
Gemini 2.5 Flash & 80.83 & 79.70 & 0.561 \\
\bottomrule
\end{tabularx}
\par
\begin{tabularx}{\columnwidth}{@{}p{0.37\columnwidth}*{4}{>{\centering\arraybackslash}X}@{}}
\toprule
\multicolumn{5}{@{}l}{\bfseries (c) Spearman correlation with mean human scores} \\
Evaluator & AE $\rho\,\uparrow$ & NC $\rho\,\uparrow$ & GDP $\rho\,\uparrow$ & EM $\rho\,\uparrow$ \\
\midrule
MiniMax-M3 & 0.638 & \bfseries 0.581 & 0.524 & 0.451 \\
Gemini 2.5 Flash & \bfseries 0.669 & 0.497 & \bfseries 0.592 & \bfseries 0.474 \\
\bottomrule
\end{tabularx}
\endgroup
\end{table}

\paragraph{Human preference results.}
Human raters favor NGIE in 426 of the 600 comparisons (71.00\%). NGIE is preferred against all five baselines, from 61.67\% against RaR to 80.83\% against Direct. The strongest human preference margins occur against Direct and AI Realtor.

\paragraph{Human alignment of pairwise judgments.}
For human--evaluator alignment, each article pair receives one automatic preference label. If the two presentation orders favor different methods, we conduct additional pairwise comparisons and assign the label to the method selected more frequently across the judgments for that pair. MiniMax-M3 matches the human majority in 501 of 600 pairs, yielding 83.50\% agreement, 82.26\% balanced accuracy, and Cohen's $\kappa$~\cite{cohen1960agreement} of 0.617. Gemini 2.5 Flash matches 485 pairs, yielding 80.83\% agreement, 79.70\% balanced accuracy, and $\kappa$ of 0.561. MiniMax-M3 has higher agreement on all three measures.

\paragraph{Human alignment of dimension scores.}
Three raters independently score the 192 articles on AE, NC, GDP, and EM. Spearman correlations~\cite{spearman1904association} are computed between mean human ratings and each evaluator's article scores. Both evaluators show positive correlations with mean human ratings across all four dimensions. MiniMax-M3 has the higher NC correlation (0.581 versus 0.497), while Gemini achieves higher correlations in AE (0.669 versus 0.638), GDP (0.592 versus 0.524), and EM (0.474 versus 0.451).

\FloatBarrier
\section{Discussion and Limitations}
\label{sec:limitations}

\paragraph{Presentation as a design decision.}
Content-centric guidance makes the choice and ordering of item details part of recommendation design. Short item introductions with sufficient metadata offer a natural setting for NGIE. Conversational realization gives the selected content a consistent, domain-appropriate voice.

\paragraph{Evidence and scope.}
Automatic and human judgments provide complementary evidence on article quality and perceived exploration motivation for the supplied profiles. Absolute dimension scores differ between evaluators, while human alignment varies across measures and dimensions. The comparisons assess generation methods with different editorial guidance. The Books ablations compare the full harness with variants that omit one of its overlapping guidance components. Reader studies could measure subsequent interest, exploration behavior, and satisfaction, while matched instruction comparisons could examine the roles of examples, personalization, and narrative organization.

\section{Conclusion}
\label{sec:conclusion}
Personalized narratives offer a content-centric form of guidance toward fixed recommendation targets. We present \method , a domain-conditioned narrative-guidance harness that coordinates preference-grounded content selection, AIDMA-inspired interest-oriented narrative planning, and conversational style realization. By guiding which item details are emphasized, how they unfold, and how they are expressed, the harness organizes preference-relevant content into a coherent narrative guidance path. Across four generators,
NGIE achieves the highest MiniMax-M3-assessed AE, GDP, and EM scores among the six methods when macro-averaged over the three domains. Human raters prefer NGIE in 426 of 600 matched comparisons (71.00\%). These findings highlight narrative organization as a promising approach to personalized item exploration.

\label{sec:main_end}

\clearpage
\flushbottom
\makeatletter
\ngie@restorefloatspacing
\makeatother
\nobalance
\makeatletter
\global\@colroom=\textheight
\global\@colht=\textheight
\global\vsize=\textheight
\makeatother
\bibliographystyle{ACM-Reference-Format}
\bibliography{references}
\appendix
\raggedbottom
\section{Evaluation Prompts}
\label{app:evaluation_prompts}
\label{app:pairwise_results}
\begingroup
\widowpenalty=0
\looseness=-1
We provide the evaluation prompts for reading-defect auditing, four-dimension scoring, and pairwise preference evaluation. The reading-defect audit is performed before dimension scoring and pairwise comparison, with its results reused in both evaluations. Figures~\ref{fig:prompt_defect_audit}--\ref{fig:prompt_pairwise_preference} present the corresponding instructions and output formats.
\par\endgroup

\par\smallskip
\noindent\begin{minipage}{\columnwidth}
\captionsetup{hypcap=false,skip=1pt}
\centering
\includegraphics[width=\columnwidth]{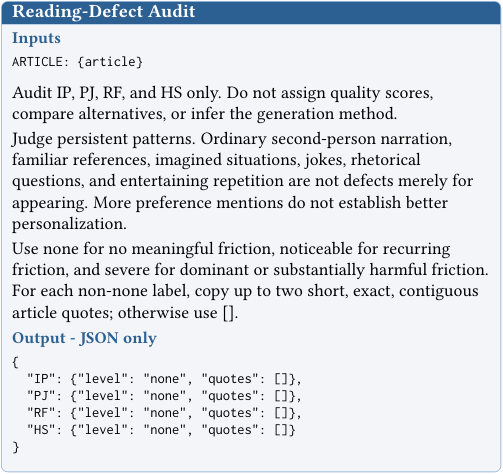}
\captionof{figure}{Reading-defect audit prompt for IP, PJ, RF, and HS, with severity labels and supporting excerpts.}
\label{fig:prompt_defect_audit}
\Description{An article-only reading-defect audit prompt specifying severity labels, supporting quotations, and JSON output.}
\end{minipage}

\par\nointerlineskip
\noindent\begin{minipage}{\columnwidth}
\captionsetup{hypcap=false,skip=1pt}
\centering
\includegraphics[width=\columnwidth]{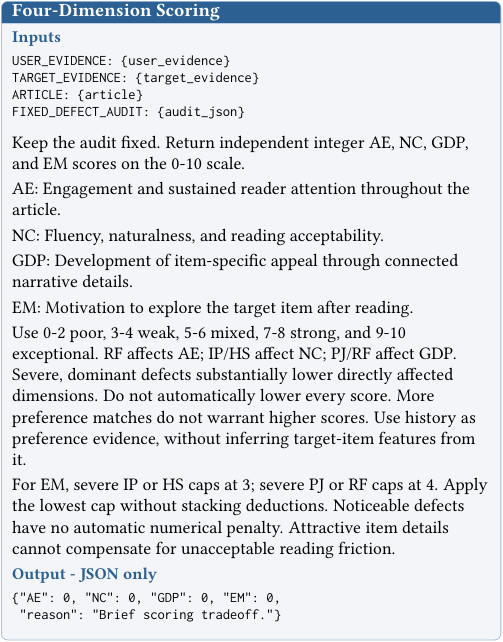}
\captionof{figure}{Four-dimension scoring prompt. The evaluator assigns AE, NC, GDP, and EM scores using the user profile, target-item metadata, article, and fixed reading-defect record.}
\label{fig:prompt_dimension_scoring}
\Description{A contextual scoring prompt with a fixed audit, dimension-specific rules and JSON output.}
\end{minipage}

\par\smallskip
\noindent\begin{minipage}{\columnwidth}
\captionsetup{hypcap=false,skip=3pt}
\centering
\includegraphics[width=\columnwidth]{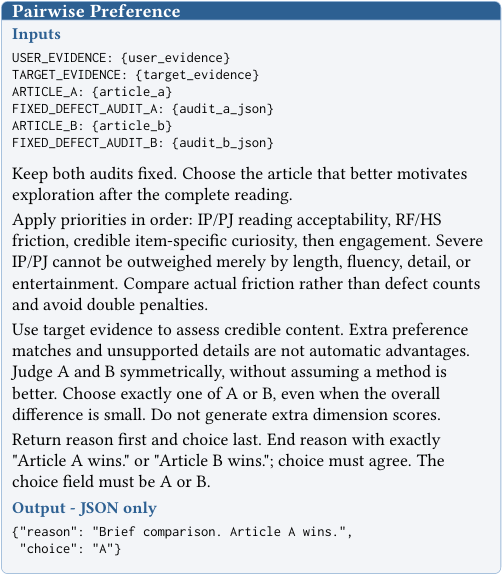}
\captionof{figure}{Binary pairwise preference prompt. The evaluator compares two articles for the same user profile and target item, using their corresponding defect records to select the article with stronger exploration guidance.}
\label{fig:prompt_pairwise_preference}
\Description{Two articles and fixed audits, ordered preference rules, and an A-or-B JSON response.}
\end{minipage}
\par\smallskip
\begingroup
\raggedright\setlength{\parindent}{1em}
\noindent Each article pair is evaluated in both presentation orders, A/B and B/A. The articles and their corresponding defect records are swapped together, and the evaluator makes a separate binary choice for each order. The choices are mapped back to the generating methods and pooled. For each baseline--generator comparison, 600 article pairs yield 1,200 judgments used to calculate the baseline win rate.
\par\endgroup

\section{Human Evaluation Protocol}
\label{app:human_evaluation_protocol}
Following existing works following~\cite{mei2026good,yin2026cwagraph}, we conduct human evaluation on 600 matched article pairs, with 120 comparisons between NGIE and each of Direct, AI Realtor, DARE, RaR, and RE$^2$. Each pair contains articles generated for the same user profile, target item, and generation model. Three independent annotators view the profile, target information, and two unlabeled articles in randomized order. They select the article more likely to motivate further exploration of the target after reading. Majority voting determines the human preference label.

For dimension-level assessment, three annotators independently rate a separate set of 192 articles on Article Engagement (AE), Natural Communication (NC), Guided Discovery Potential (GDP), and Exploration Motivation (EM), each on a 0--10 scale. Mean human ratings are compared with automatic scores using Spearman's rank correlation. We assess pairwise human--evaluator alignment using agreement, balanced accuracy, and Cohen's $\kappa$. With NGIE treated as the positive class, the confusion counts (TP, FN, FP, TN) are (363, 63, 36, 138) for MiniMax-M3 and (351, 75, 40, 134) for Gemini 2.5 Flash.
\onecolumn
\section{Qualitative Case Study}
\label{app:case_study}
\begingroup
\setlength{\intextsep}{0pt}
\begin{figure}[H]
\centering
\includegraphics[width=\textwidth]{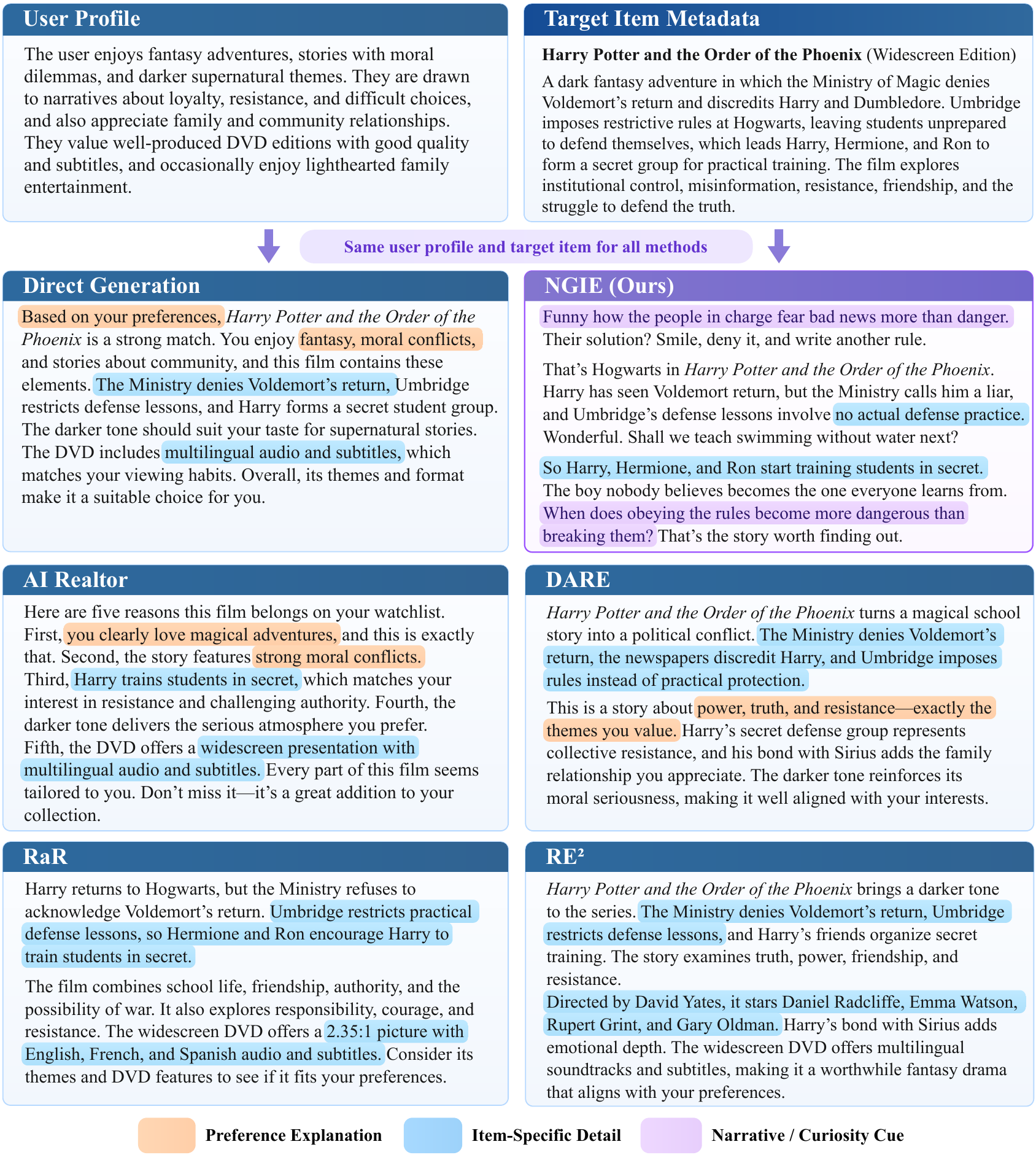}
\caption{Qualitative comparison of six generation methods for \textit{Harry Potter and the Order of the Phoenix}. All methods use the same user profile and target-item metadata. Highlighted excerpts illustrate preference explanations, item-specific details, and narrative curiosity cues.}
\label{fig:the_square_case}
\Description{A two-column comparison for Harry Potter and the Order of the Phoenix shows the shared user profile and target metadata above six narrative cards: Direct Generation, NGIE, AI Realtor, DARE, RaR, and RE2. Orange highlights mark preference explanations, blue highlights mark item-specific details, and purple highlights mark narrative or curiosity cues.}
\end{figure}
\endgroup
\twocolumn
Figure~\ref{fig:the_square_case} compares six articles generated for \textit{Harry Potter and the Order of the Phoenix} using the same user profile and target-item metadata. Although all methods draw on relevant film details, they differ substantially in how these details are presented to the reader.
\par
\medskip
\setlength{\parindent}{1em}
\noindent Direct Generation repeatedly explains the film's relevance through explicit preference matching, while AI Realtor organizes similar claims into a promotional list, ending with a forceful recommendation. DARE emphasizes themes of power and resistance but devotes considerable attention to explaining their alignment with the user's preferences. RaR and RE$^{2}$ rely more heavily on plot summaries, cast information, and DVD specifications, leaving limited space for curiosity-driven narrative development. These approaches establish topical relevance, but repetitive justifications, promotional language, and descriptive information weaken the progression of reader interest.

In contrast, NGIE begins with an ironic observation about authorities denying danger, immediately establishing a relatable hook. It then introduces Umbridge's ban on defensive practice, using conversational humor to highlight the absurdity of the situation. As Harry shifts from a discredited witness to someone his classmates depend on, the narrative develops a concrete conflict around trust and resistance. The closing question---whether obeying the rules can become more dangerous than breaking them---leaves this tension unresolved and invites further exploration. Through relevant content selection, progressive narrative organization, and conversational expression, NGIE transforms item-specific details into a coherent narrative guidance path.

\makeatletter
\@ACM@balancefalse
\makeatother
\end{document}